\documentclass{article}
\usepackage{footnote}
\makesavenoteenv{figure}
\usepackage{arxiv}
\usepackage[font=small]{caption}
\usepackage[utf8]{inputenc}
\usepackage[T1]{fontenc}
\usepackage{CJKutf8}
\usepackage{microtype}
\usepackage{amsmath}
\usepackage{amssymb,amsthm}
\usepackage{makecell}

\usepackage[table,dvipsnames]{xcolor}
\definecolor{kimiblue}{rgb}{0.09,0.5,0.99}
\usepackage[breaklinks,colorlinks,allcolors=kimiblue]{hyperref}
\usepackage{url}            % simple URL typesetting
\usepackage{booktabs}       % professional-quality tables
\usepackage{amsfonts}       % blackboard math symbols
\usepackage[normalem]{ulem}
\usepackage{xcolor}         % color support
\usepackage{nicefrac}       % compact symbols for 1/2, etc.
\usepackage{textgreek}
\usepackage{graphicx}
\usepackage{standalone} % allows \input of self-contained .tex figures
\usepackage{anyfontsize} % big absolute font sizes in the benchmark figure
\usepackage{tikz}
\usetikzlibrary{arrows.meta, positioning, calc, shapes.geometric, shapes.misc, fit, backgrounds}
\usepackage{pgfplots}
\usepackage{pgfplotstable}
\usepackage{listings}
\usepackage[utf8]{inputenc}
\usepackage{doi}

\usepackage[ruled,linesnumbered]{algorithm2e}
\IncMargin{1.5em}   % 关键：把行号收进正文边界

\usepackage{multirow}
\usepackage{multicol}
\usepackage{xcolor}
\usepackage{subcaption}
\usepackage[normalem]{ulem}
\usepackage{amsmath,amsfonts,bm}

\usepackage{booktabs}
\usepackage{tabularx}

\usepackage{enumitem}
\usepackage{subcaption}
\usepackage{adjustbox}
\usepackage{array}
\usepackage{makecell}
\usepackage{wrapfig}
\usepackage{ulem}
\usepackage[
    backend=biber,
    citestyle=numeric,
    bibstyle=numeric,
    mincitenames=1,
    maxcitenames=1,
    maxbibnames=3,
]{biblatex}
\makeatletter
\renewcommand{\@makefntext}[1]{%
    \parindent=0pt\noindent
    \@makefnmark\hspace{0.3em}#1%
}
\makeatother

\newcommand{\name}[0]{\textsc{TraceCraft}\xspace}

\newcommand{\citep}[1]{\parencite{#1}}
\setlist[itemize]{leftmargin=\dimexpr 12pt}
\setlist[enumerate]{leftmargin=\dimexpr 12pt}

\title{\name: Synthesizing and Verifying Agent Trajectories in Executable Environments}

\author{Xingshan Zeng, Haiwei Xue, Jinbin Fu, Dingsheng Li, Lideng Feng, Peng Xiao, Zisen Lin, \\\textbf{Yanjie Duan, Xin Jiang}\\Small \& Agile Commando, Huawei Technologies Co., Ltd}
\date{}

\renewcommand{\headeright}{Technical Report}
\renewcommand{\undertitle}{Technical Report}
\renewcommand{\shorttitle}{\name}

\definecolor{darkblue}{rgb}{0.0, 0.0, 0.5}
\definecolor{darkgreen}{rgb}{0.0, 0.5, 0.0}
\definecolor{darkred}{rgb}{0.5, 0.0, 0.0}
\definecolor{darkpurple}{rgb}{0.5, 0.0, 0.5}
\definecolor{brickred}{HTML}{b92622}

\begin{document}
\maketitle

\vspace{-17pt}
\begin{abstract}
Training reliable tool-using agents requires interaction data that reflects realistic user behavior, executable actions, and verifiable outcomes.
Synthesizing such data is challenging because task feasibility depends on environment state and domain policies, while successful completion alone does not establish the correctness of intermediate actions.
We introduce \name, a modular framework for synthesizing and verifying multi-turn agent trajectories in executable environments.
The framework composes scenarios from available capabilities, user profiles, and environment profiles, and jointly generates tasks and success specifications grounded in the initial state.
An adaptive user simulator interacts with an assistant that uses an interchangeable agent backbone to act in the executable environment.
Quality control combines general rule-based checks, model-based assessment, and policy- and observation-derived invariants.
Across four environment sources, the pipeline retains over 8k trajectories containing over 90k trainable assistant turns after quality control.
Supervised fine-tuning improves the average score across four representative benchmarks for both Qwen3-4B and Qwen3-8B, achieving competitive results compared to existing datasets.
These results support combining executable interaction, adaptive user simulation, and fine-grained verification to produce useful supervision for agent post-training. The code is publicly available\footnote{\url{https://gitcode.com/Ascend-SACT/Agentic-PostTraining/tree/main/DataEngineering/DataGen_Framework}\\\url{https://gitcode.com/Ascend-SACT/Agentic-PostTraining/tree/main/DataEngineering/DataCheck_Rule}\\\url{https://gitcode.com/Ascend-SACT/Agentic-PostTraining/tree/main/DataEngineering/DataCheck_MQA}\\\url{https://gitcode.com/Ascend-SACT/Agentic-PostTraining/tree/main/DataEngineering/DataCheck_MEC}}.
\end{abstract}

\section{Introduction}
\label{sec:intro}

Large language model (LLM) agents interpret user requests, plan and execute actions through external tools, and adapt their decisions as new information becomes available.
These capabilities enable agents to handle tasks ranging from simple ones like checking the weather to complex workflow coordination across multiple applications~\citep{tangToolAlpacaGeneralizedTool2023,zhangAFlowAutomatingAgentic2024,trivedi-etal-2024-appworld}.
Two common approaches to improving these capabilities are supervised fine-tuning (SFT), in which agents learn from demonstrations~\citep{liuToolACEWinningPoints2025,prabhakarAPIGenMTAgenticPipeline2025}, and reinforcement learning (RL), in which agents learn from feedback on their own actions~\citep{songEnvScalerScalingToolInteractive2026,xuEnvFactoryScalingToolUse2026}.
A central bottleneck for both approaches is obtaining reliable supervision at scale.
As tasks span multiple dialogue turns and tool calls, the appropriate action at each step depends on what the user has communicated, what previous actions have changed, and which constraints apply at that point.

Synthetic data generation offers a way to scale supervision for such interactions~\citep{zengWhatMakesGood2026}.
A common approach is to derive tasks from an environment's capabilities and synthesize trajectories that illustrate how agents can accomplish them.
Given a set of tool descriptions, LLMs can simulate the roles of users, assistants, and tools to generate multi-turn dialogues~\citep{tangToolAlpacaGeneralizedTool2023,liuToolACEWinningPoints2025,wangToolFlowBoostingLLM2025}.
An alternative line of research adopts different generation pipelines, where target tasks, interaction trajectories, or intermediate structures can be specified first to guide the whole generation~\citep{chenFacilitatingMultiturnFunction2025,zengToolACEMTNonAutoregressiveGeneration2026,wangTrajectory2TaskTrainingRobust2026}, for finer-grained control over task difficulty, interaction complexity, and dependencies among tool calls.
More recent work grounds both task generation and trajectory collection in executable environments~\citep{songEnvScalerScalingToolInteractive2026,xuEnvFactoryScalingToolUse2026}.

Despite these advances, synthesizing high-quality agentic data from executable environments still presents two fundamental challenges.
The first concerns the \textbf{executability and verifiability of generated tasks and trajectories}.
A generated task should be achievable through the available tools under the given environment state and domain-specific constraints.
Meanwhile, whether it is achieved successfully should be sufficiently well-defined to support reliable verification, while accommodating alternative valid solutions.
The second challenge lies in the \textbf{realism of user-agent interactions}.
On the user side, synthesized requests should reflect plausible human intentions, preferences, and implicit constraints, with interaction behaviors that adapt naturally to the agent's responses and execution outcomes.
On the agent side, actions should be performed within real agent frameworks, with tool responses and state transitions determined by actual execution in the underlying environments.
Preserving realism on both sides is essential for narrowing the gap between synthesized training trajectories and real-world agent deployment.

In this report, we introduce \name, a modular framework for synthesizing and verifying agent trajectories in existing executable environments.
The framework separates capabilities, intent, and rules by composing each scenario from the available skills and tools, a user profile, and an environment profile.
Given a scenario, we jointly generate a task and its success specification from the initial environment state.
The specification defines what constitutes success before the interaction begins, without prescribing a sequence of actions.

A lightweight user agent receives the user's goals and preferences, and then initiates the dialogue. It responds to clarification questions, and can independently check the effects of the assistant's actions through authorized tools.
The assistant learns about the user's preferences through dialogue and invokes tools within its native agent framework.
The underlying environment executes each call and determines the resulting observations and state changes.

We use the resulting execution evidence to assess both task completion and the correctness of individual steps.
Building on the two-layer verification~\citep{liuToolACEWinningPoints2025,zengToolACEMTNonAutoregressiveGeneration2026} and the constraint-based diagnosis method of AgentRx~\citep{barke-etal-2026-agentrx}, we complement general rule-based and model-based checks with invariants derived from domain policies and observations within each trajectory.
Apart from trajectory-level filtering, we further apply fine-grained step-level masking, where assistant steps flagged as erroneous are excluded from the training loss.
These steps remain in context so that the model can learn from subsequent corrections without receiving direct supervision on the errors themselves.

Applying \name to environments from four sources yields over 8k trajectories with 90k learnable assistant turns after quality control.
Experiments on four benchmarks show that fine-tuning on these trajectories improves the average score of both Qwen3-4B and Qwen3-8B.

\section{Architecture}
\label{sec:arch}

\begin{figure}[htbp]
    \centering
    \includegraphics[width=0.8\linewidth]{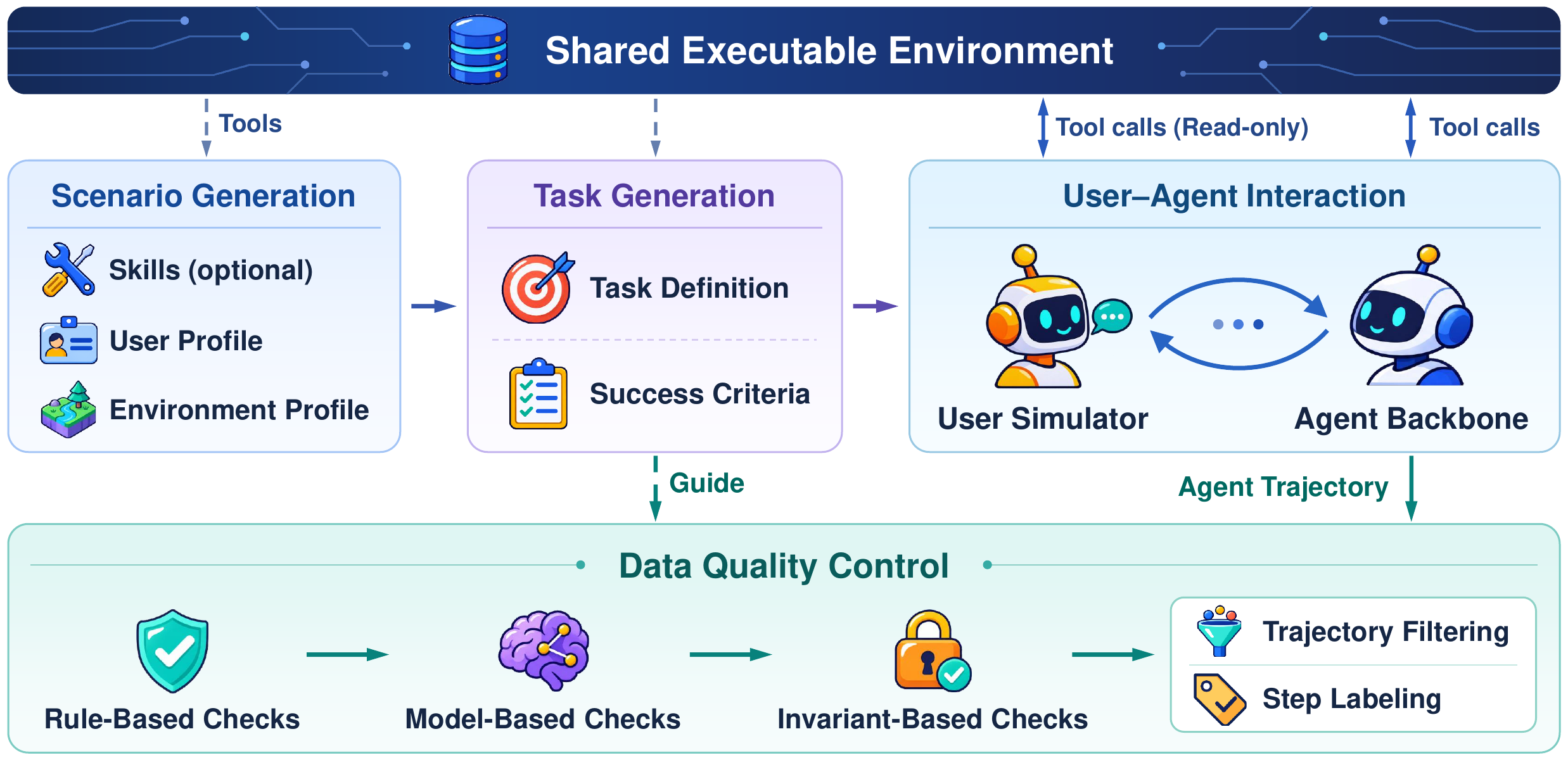}
    \caption{Overview of the \name framework.}
    \label{fig:framework}
\end{figure}

Our \name is organized as a staged pipeline with a shared environment layer and interchangeable agent backends. The stages are deliberately separated because they answer different questions: what world should be simulated (scenario), what should the agent accomplish (task), how should the user communicate and how should the agent act (user-agent loop). Finally, to ensure the resulting trajectories are valid, we build another multi-layer data verification procedure following previous work~\citep{liuToolACEWinningPoints2025,zengToolACEMTNonAutoregressiveGeneration2026,barke-etal-2026-agentrx}. The overall structure is shown in Figure~\ref{fig:framework}.

\subsection{Design principles}
\label{sec:arch-principles}

Our \name framework is guided by three core principles:

\begin{itemize}[left=0pt]
    \item \textbf{Modularity.}
    The framework decomposes the pipeline into loosely coupled modules with well-defined interfaces. Each module can be independently developed, upgraded, or replaced with minimal impact on the rest of the pipeline. This design also enables flexible composition of different modules to accommodate diverse synthesis requirements.

    \item \textbf{Realism.}
    We aim to minimize the gap between synthesized trajectories and real-world agent interactions. Tasks are grounded in executable environments, where tool responses and state transitions are determined by actual execution. Agents operate within real agent frameworks, preserving the interaction protocols, execution constraints, and failure modes encountered in practical deployments.

    \item \textbf{Verifiability.}
    We prioritize the generation of tasks and trajectories whose quality can be reliably assessed at low cost. Wherever possible, we leverage executable checks, observable environment states, and explicit invariants to verify task feasibility, action correctness, and goal completion. Model-based evaluation complements these checks for aspects that are difficult to formalize, enabling scalable and cost-effective quality assurance.
\end{itemize}

\subsection{Scenario Generation}
\label{sec:arch-scene}

\begin{wrapfigure}{r}{0.5\textwidth}
    \centering
    \includegraphics[width=\linewidth]{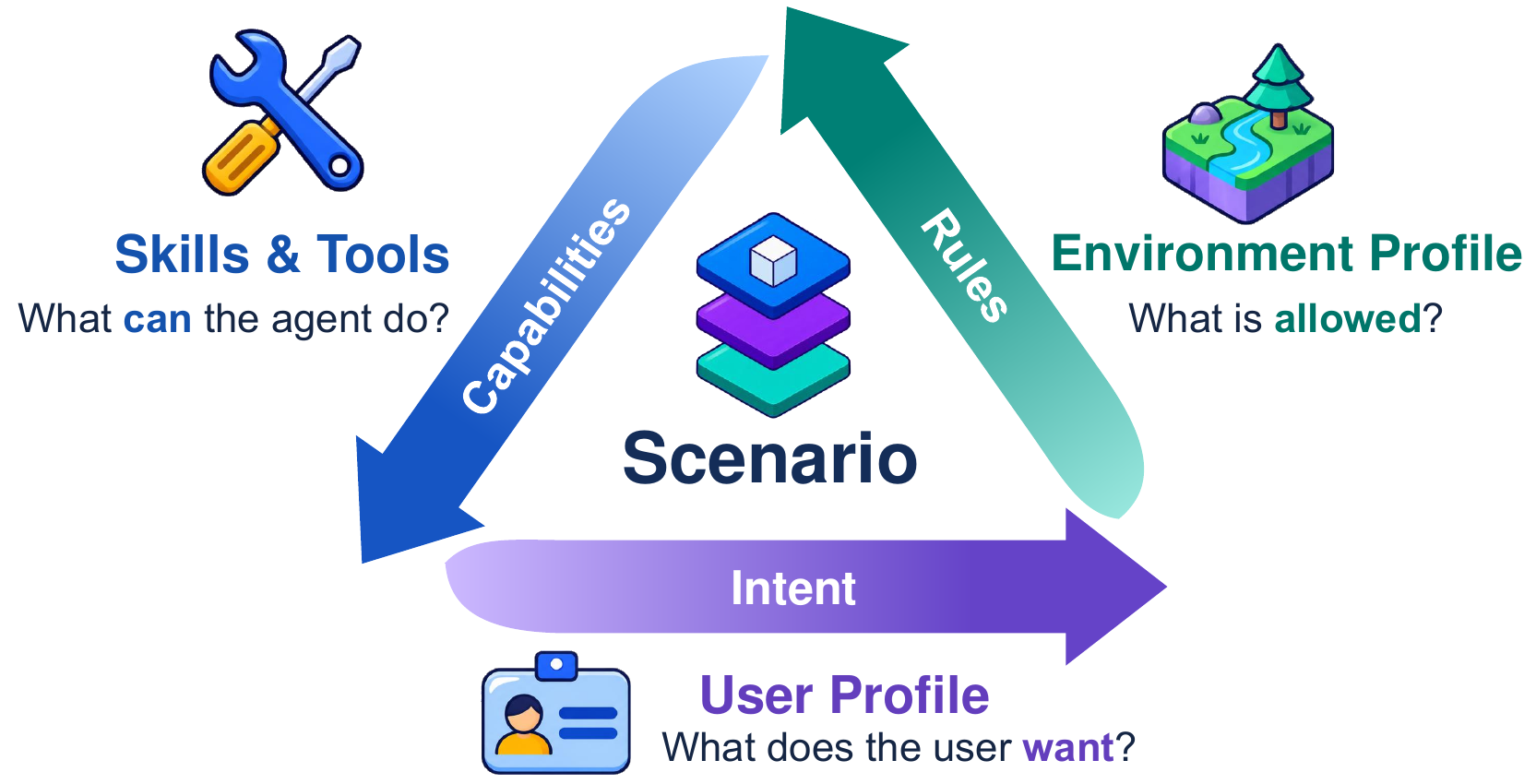}
    \caption{Scenario composition through the separation of capabilities, intent, and rules, represented by Skills/Tools, User Profile, and Environment Profile, respectively.}
    \label{fig:scenario}
    \vspace{-0.2cm}
\end{wrapfigure}

Our scenario generation framework follows the principle of \textbf{separating capabilities, intent, and rules} through three complementary layers (Figure~\ref{fig:scenario}).
The \textbf{Skills/Tools} layer defines what the agent can do, the \textbf{User Profile} specifies what the user wants to achieve, and the \textbf{Environment Profile} establishes what the agent is permitted to do.
Each layer can evolve or change independently, allowing flexible composition across diverse capabilities, user goals, and environmental constraints.
Together, these layers define a self-contained virtual world in which agents can explore alternative strategies and their behavior can be systematically verified against user goals and environmental rules.
All three layers are grounded in an existing executable environment, which provides the underlying operational semantics, domain-specific policies, and state transition mechanisms.
In this work, we focus on generating diverse scenarios within existing environments and leave the construction of new environments beyond the scope of this framework, as developing robust and realistic environments constitutes a substantial research challenge in its own right~\citep{songEnvScalerScalingToolInteractive2026,xuEnvFactoryScalingToolUse2026}.
The \textit{Skills/Tools} layer is primarily derived from the executable tools provided by the underlying environment.
Depending on the agent framework, these tools can either be exposed directly through their native interfaces or organized into higher-level skills that encapsulate related functionalities.

\paragraph{User Profile.}
The User Profile models the subjective context of a simulated user, capturing the individual characteristics, preferences, and latent requirements that shape their intentions and interaction behaviors.
Conditioned on the available skills and the corresponding domain, we construct user profiles along three complementary dimensions:

\begin{itemize}[left=0pt]
    \item \textbf{Role} characterizes the user's identity, domain familiarity, and behavioral tendencies, providing contextual grounding for the generation of plausible user intentions and interaction patterns.
    \item \textbf{Preferences} capture the user's individual inclinations regarding communication style, technical expertise, risk tolerance, and task urgency, introducing behavioral diversity across interactions.
    \item \textbf{Hidden Constraints} represent implicit requirements, unspoken assumptions, and unacceptable actions that influence the user's acceptance of a potential solution but may not be explicitly communicated at the outset.
\end{itemize}

A central consideration in our design is the \textbf{partial observability of user intentions}.
While the complete user profile is accessible to the user simulator, the agent can only acquire user-specific information through interaction.
For instance, a user requesting a product exchange may have an unstated budget limit or a strict delivery deadline, both of which substantially affect the suitability of candidate solutions.
Such information asymmetry creates opportunities for agents to actively elicit missing information, resolve ambiguities, and adapt their decisions throughout the interaction.
Moreover, the explicit representation of latent requirements provides additional criteria for evaluating whether an agent's behavior satisfies the user's underlying needs beyond nominal task completion.

\paragraph{Environment Profile.}
The Environment Profile characterizes the objective context in which an interaction takes place.
It specifies the domain-specific constraints, initial world state, and execution configuration of a scenario, providing a consistent foundation for subsequent task generation, agent execution, and trajectory verification.
Its design comprises three principal components:

\begin{itemize}[left=0pt]
    \item \textbf{Policy Guidelines} specify the domain-specific business rules, operational constraints, and information access restrictions governing agent behavior.
    Together with the available skills and tools, these guidelines determine the set of permissible actions under a given environment state.

    \item \textbf{Initial State} captures a snapshot of the environment prior to interaction, including relevant entities, their attributes and relationships, and the states of associated external systems.
    It grounds subsequent task generation in concrete and accessible entities while establishing a reference point for verifying the state transitions induced by agent actions.

    \item \textbf{Execution Configuration} specifies the execution context and dependencies of the environment, including the deployment stage and external service configurations.
    This abstraction enables the same scenario to be instantiated under different execution settings, accommodating varying requirements for reproducibility and scalability.
\end{itemize}

In particular, the explicit representation of the initial state is essential for maintaining \textbf{causal consistency} throughout the synthesis pipeline.
By grounding user intentions and task specifications in an established world state, we reduce potential inconsistencies between the generated interaction context and the underlying environment.
Furthermore, state transitions observed during execution provide objective evidence for assessing action correctness, policy compliance, and task completion.

\paragraph{Scenario Composition.}
The composition of the three layers establishes the contextual conditions under which tasks and interactions can be generated.
We explicitly decouple scenario generation from task generation, allowing a single scenario to support multiple distinct yet contextually consistent tasks.
For example, given the same retail environment snapshot, a user may inquire about delivery status, request a refund, or initiate a product exchange, subject to the corresponding order states and business policies.
This separation facilitates the reuse of environment states and user profiles, improves synthesis efficiency, and enables systematic exploration of diverse combinations of user intentions, agent capabilities, and environmental constraints.
User and environment profiles can be independently recombined before task generation to create a wider range of scenarios.

\subsection{Task Generation}
\label{sec:arch-task}

Given a scenario constructed in Section~\ref{sec:arch-scene}, the task generation module instantiates concrete user objectives grounded in the underlying executable environment.
The central objective is to generate tasks that are both \textbf{executable} and \textbf{verifiable}.
Executability requires that the intended objectives are achievable through the available skills and tools under the given environment state and operational constraints.
Verifiability requires that task completion can be assessed through well-defined criteria supported by observable evidence from the interaction trajectory and environment states.
To this end, we jointly generate two complementary components for each task: a \textit{Task Definition} that specifies the objectives of the interaction and a \textit{Success Specification} that establishes the criteria for evaluating its completion.

\paragraph{Task Definition.}
The task definition translates the contextual information provided by the scenario into concrete and actionable user requirements.
Conditioned on the user profile, environment state, and available skills and tools, we employ an LLM to generate structured task definitions comprising three primary components:

\begin{itemize}[left=0pt]
    \item \textbf{Explicit Goals} specify the objectives that the user intends to communicate directly to the agent.
    These objectives are grounded in concrete entities and their corresponding states within the environment, providing the necessary context for subsequent reasoning and execution.

    \item \textbf{Implicit Goals} capture task-specific requirements derived from user preferences, hidden constraints, and contextual information that may not be explicitly articulated during the interaction.
    These requirements introduce additional reasoning and interaction challenges, particularly when the agent needs to infer user intentions, elicit missing information, or reconcile competing constraints.

    \item \textbf{Relevant Skills and Tools} identify the available capabilities that may be required to accomplish the task, establishing a connection between the generated objectives and the executable operations supported by the environment.
\end{itemize}

To promote task complexity, we encourage the generation of composite objectives.
For example, in a retail scenario, a user may request simultaneous exchanges of multiple products within a delivered order, subject to specific product attributes and alternative preferences when the desired variants are unavailable.
Fulfilling such a request requires the agent to retrieve order information, inspect available product variants, reason over user preferences, and execute the appropriate exchange operations.
Grounding these objectives in the existing environment state and tool capabilities reduces the likelihood of generating tasks involving unachievable goals. 

\paragraph{Success Specification.}
To facilitate reliable and scalable trajectory evaluation, we explicitly incorporate verification requirements into the task generation process.
For each generated task, we construct a structured success specification that decomposes the overall objectives into a set of individually verifiable criteria.
Each criterion specifies the condition to be satisfied, the corresponding verification logic, and the appropriate verification method.
Depending on the nature of the requirement, we support three complementary verification methods.

\begin{itemize}[left=0pt]
    \item \textbf{Rule-based Verification} evaluates objectively measurable conditions through deterministic checks over tool invocations, function arguments, execution results, and environment states.
    This method is particularly suitable for requirements that admit precise programmatic evaluation.

    \item \textbf{Model-based Verification} employs an LLM to assess semantic requirements that are difficult to formalize through deterministic rules, such as the adequacy of an explanation, the interpretation of ambiguous intentions, and adherence to user communication preferences.

    \item \textbf{Hybrid Verification} combines deterministic checks with model-based judgments to evaluate requirements involving both execution correctness and contextual reasoning.
\end{itemize}

We prioritize rule-based verification whenever sufficient execution evidence is available to improve evaluation consistency and reduce computational overhead.
Individual verification results can be aggregated through conjunctive or weighted evaluation, depending on the relative importance and necessity of each criterion.
This decomposition further enables fine-grained identification of partially fulfilled objectives and specific failure modes, providing informative supervision beyond a binary task-level success signal.

\paragraph{Task Instantiation.}
In practice, we employ structured prompting with optional few-shot demonstrations to jointly generate task definitions and success specifications under a predefined schema.
The generation process is conditioned on concrete environment records, domain-specific policies, user profiles, and tool descriptions to maintain consistency between user objectives, executable capabilities, and verification requirements.
The resulting task representation serves two complementary purposes in the downstream synthesis pipeline.
The task definition guides the user simulator in expressing and pursuing the intended objectives throughout the interaction, while the success specification provides task-specific references for subsequent trajectory verification and quality control.
By establishing evaluation criteria prior to interaction, we decouple the specification of task success from the particular trajectory produced by an agent.

\subsection{User Simulation}
\label{sec:arch-user}

We implement the user simulator as a \textbf{lightweight agent} that assumes the role of a user seeking assistance.
It shares several fundamental capabilities with the assistant agent, including autonomous tool invocation, context management, and knowledge retrieval, while operating under a distinct role, objective, and information boundary.
Specifically, the user simulator is responsible for initiating requests, communicating requirements, responding to clarification questions, and assessing task progress from the user's perspective.
This design enables the simulation of adaptive user behaviors throughout multi-turn interactions, including behaviors that require independent observations of the underlying environment.

\paragraph{Input Construction.}
The user simulator requires only two primary inputs derived from the preceding modules: a user persona and a task description. Both are constructed by selectively extracting information from the generated scenario and task, respectively.

\begin{itemize}[left=0pt]
    \item \textbf{User Persona} incorporates the user profile and relevant contextual information from the scenario, including the user's identity, role, preferences, and hidden constraints. Privileged information, such as the complete initial environment state and internal database records, is excluded from the simulator's input.

    \item \textbf{Task Description} specifies the explicit and implicit goals that the simulated user seeks to accomplish. The success specification and verification logic are withheld to prevent the simulator from exploiting evaluation-related information when interacting with the assistant agent.
\end{itemize}

This selective exposure of information preserves the partial observability inherent in real-world interactions. The simulator has access to its own intentions and personal constraints, while additional information about the environment must be acquired through interaction or authorized user-side tools.

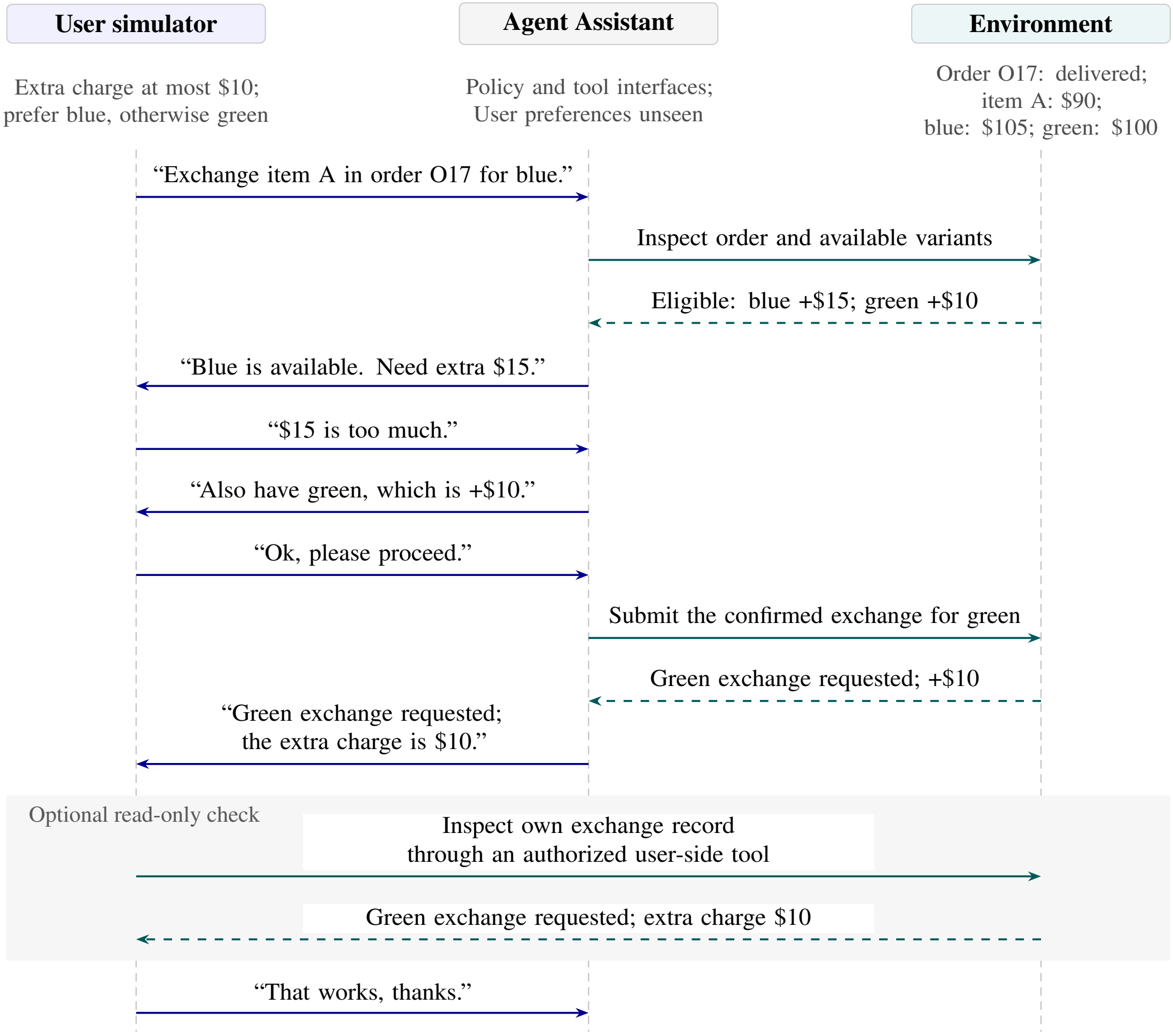
\begin{figure}[!htbp]
    \centering
    % Editable sequence diagram; loaded within a figure in Section 2.4.
\begin{tikzpicture}[
    x=1cm,y=1.3cm,
    font=\fontsize{8.5pt}{10pt}\selectfont,
    participant/.style={rounded corners=2pt,draw=black!20,minimum width=3.2cm,minimum height=0.48cm,font=\small\bfseries},
    context/.style={align=center,text width=3.3cm,font=\fontsize{8pt}{9.5pt}\selectfont,text=black!70},
    dialogue/.style={-{Stealth[length=1.6mm]},draw=blue!55!black,line width=0.7pt},
    action/.style={-{Stealth[length=1.6mm]},draw=teal!70!black,line width=0.7pt},
    observation/.style={action,dashed},
    message/.style={above=2pt,align=center,text width=5.1cm,fill=white,inner sep=1pt}
]
    \node[participant,fill=blue!6] at (0,0) {User simulator};
    \node[participant,fill=gray!8] at (5.6,0) {Agent Assistant};
    \node[participant,fill=teal!7] at (11.2,0) {Environment};
    \node[context] at (0,-0.75) {Extra charge at most \$10;\\prefer blue, otherwise green};
    \node[context] at (5.6,-0.75) {Policy and tool interfaces;\\User preferences unseen};
    \node[context] at (11.2,-0.75) {Order O17: delivered;\\item A: \$90;\\blue: \$105; green: \$100};
    \foreach \x in {0,5.6,11.2}
        \draw[black!25,densely dashed] (\x,-1.2) -- (\x,-9.6);

    \draw[dialogue] (0,-1.65) -- node[message] {``Exchange item A in order O17 for blue.''} (5.6,-1.65);
    \draw[action] (5.6,-2.25) -- node[message] {Inspect order and available variants} (11.2,-2.25);
    \draw[observation] (11.2,-2.85) -- node[message] {Eligible: blue +\$15; green +\$10} (5.6,-2.85);
    \draw[dialogue] (5.6,-3.45) -- node[message] {``Blue is available. Need extra \$15.''} (0,-3.45);
    \draw[dialogue] (0,-4.05) -- node[message] {``\$15 is too much.''} (5.6,-4.05);
    \draw[dialogue] (5.6,-4.65) -- node[message] {``Also have green, which is +\$10.''} (0,-4.65);
    \draw[dialogue] (0,-5.25) -- node[message] {``Ok, please proceed.''} (5.6,-5.25);
    \draw[action] (5.6,-5.85) -- node[message] {Submit the confirmed exchange for green} (11.2,-5.85);
    \draw[observation] (11.2,-6.45) -- node[message] {Green exchange requested; +\$10} (5.6,-6.45);
    \draw[dialogue] (5.6,-7.05) -- node[message] {``Green exchange requested;\\the extra charge is \$10.''} (0,-7.05);

    \fill[gray!7] (-1.6,-7.35) rectangle (12.8,-8.92);
    \node[anchor=west,font=\fontsize{8pt}{9pt}\selectfont,text=black!65] at (-1.45,-7.55)
        {Optional read-only check};
    \draw[action] (0,-8.12) -- node[message,text width=7cm] {Inspect own exchange record through an authorized user-side tool} (11.2,-8.12);
    \draw[observation] (11.2,-8.72) -- node[message,text width=7cm] {Green exchange requested; extra charge \$10} (0,-8.72);
    \draw[dialogue] (0,-9.42) -- node[message] {``That works, thanks.''} (5.6,-9.42);
\end{tikzpicture}
    \caption{Illustrative retail exchange. Time progresses downward. Solid arrows indicate dialogue or tool requests, and dashed arrows indicate tool responses. Only the user simulator sees the optional read-only check and its result. Both are excluded from the assistant's training trajectory.}
    \label{fig:retail-interaction}
\end{figure}

Figure~\ref{fig:retail-interaction} illustrates this information boundary through a retail exchange. The user requests blue but rejects the \$15 surcharge without stating a budget. The assistant then offers green for an additional \$10 and obtains confirmation before submitting the exchange.

\paragraph{Agentic User Simulation.}
The simulator adopts a role-reversed interaction mechanism in which the underlying LLM generates actions and responses from the user's perspective.
In addition to natural language communication, the simulator supports several agentic capabilities that enable more realistic and contextually consistent user behaviors.

\begin{itemize}[left=0pt]
    \item \textbf{Skill and Tool Invocation.}
    The simulator can autonomously invoke user-side skills and tools to inspect environment states, perform user-specific operations, and verify the outcomes of assistant actions.
    Relevant skills are dynamically selected through embedding-based similarity matching between the user persona and skill descriptions, with detailed tool specifications loaded on demand.

    \item \textbf{Context Management.}
    The simulator maintains a conversation history that incorporates previous exchanges, its own tool invocations, and the corresponding observations.
    This allows subsequent decisions to account for previously communicated information, evolving task progress, and unresolved requirements. To accommodate long-horizon interactions, the simulator also supports context compression and employs a rolling summarization mechanism that is triggered when the accumulated context exceeds a predefined token threshold.

\end{itemize}

An important capability of this design is \textbf{independent environment observation}.
For example, after an assistant reports that an exchange has been successfully requested, the simulated user may independently inspect the records through an available tool (Figure~\ref{fig:retail-interaction}).
If the observed state contradicts the assistant's claim, the simulator can request further clarification or corrective action.
Such behavior introduces environment-grounded feedback into the interaction and creates opportunities for the assistant to identify and recover from execution failures.

We generally give the user simulator read-only access so that it can inspect the environment without interfering with the assistant's actions.

\paragraph{Retrieval-Augmented User Simulation.}
To support the simulation of users with varying levels of domain expertise, we further equip the simulator with an optional retrieval-augmented generation (RAG) mechanism.
This mechanism provides access to external knowledge relevant to the underlying environment and downstream application domain, enabling the simulator to formulate more informed requests and contextually appropriate follow-up questions.

\paragraph{Interactive Trajectory Generation.}
Upon receiving the user persona and task description, the simulator autonomously initiates the interaction by formulating an initial request consistent with its assigned role and objectives.
The simulator and the assistant agent subsequently engage in an iterative interaction process, during which both parties may independently invoke their respective tools and update their internal contexts based on newly acquired observations.
At each turn, the simulator determines whether to provide additional information, refine its requirements, inspect the environment, request further assistance, or conclude the interaction.

The simulator's internal tool invocations and observations remain private to its own execution context, with only its conversational responses exposed to the assistant agent.
The resulting training trajectory is recorded from the assistant's perspective, preserving the exchanged messages and assistant-side tool interactions while excluding the simulator's internal execution traces.
Finally, the simulator's decision to terminate an interaction is decoupled from the subsequent assessment of task success, which is independently conducted by the quality control module according to the predefined verification criteria.

\subsection{Agent Backbone}
\label{sec:arch-agent}

Our synthesis framework adopts a \textbf{framework-agnostic} design that allows existing agent frameworks to serve as the execution backbone.
In principle, any agent framework can be integrated, provided that it supports interaction with the underlying environment, integration of the corresponding skills, and execution of custom tools.
This design preserves the native capabilities of existing agent frameworks, including planning, memory management, context compression, and error recovery, enabling trajectory generation under realistic agent execution settings.

\paragraph{Concurrent Execution.}
To support large-scale data synthesis, we employ an asynchronous execution pipeline that enables multiple tasks to be processed concurrently.
Each task maintains an independent interaction session with its own conversation history and environment state, preventing interference across concurrent executions.
The pipeline further supports checkpointing and resumption to facilitate reliable trajectory collection at scale.

\paragraph{Trajectory Export.}
Since the synthesized trajectories are intended for agent post-training, we export interaction records from the perspective of the assistant agent.
Each trajectory preserves the user messages, assistant responses, agent-side tool invocations, and corresponding environment observations in chronological order.
Internal operations of the user simulator are excluded to ensure that the resulting training data reflects the information available to the agent during actual execution.

\subsection{Data Quality Control}
\label{sec:arch-qc}

The quality of synthesized trajectories is critical to the effectiveness of agent post-training.
Despite grounding interactions in executable environments, synthesized trajectories may still contain various types of errors, including hallucinated tool arguments, misinterpretations of environment feedback, violations of domain-specific policies, and incomplete task execution.
Moreover, successful task completion does not necessarily imply the correctness of every intermediate step, particularly in long-horizon interactions involving multiple tool invocations and state transitions.

To address these challenges, we develop a three-layer quality control framework comprising \textbf{General Rule-based Verification} and \textbf{General Model-based Verification}~\citep{liuToolACEWinningPoints2025,zengToolACEMTNonAutoregressiveGeneration2026}, followed by \textbf{Invariant-based Verification}~\cite{barke-etal-2026-agentrx}.
These layers provide complementary assessments of structural validity, semantic adequacy, and execution correctness, respectively.
Also, we distinguish between \textit{trajectory-level filtering} and \textit{step-level labeling}, allowing us to eliminate fundamentally invalid trajectories while preserving useful supervision from trajectories containing localized errors.

Table~\ref{tab:quality-control-examples} applies these checks to possible failure variants of the retail scenario in Figure~\ref{fig:retail-interaction}, distinguishing trajectory-level rejection from the localization of erroneous assistant steps.

\begin{table}[!htbp]
    \centering
    \small
    \setlength{\tabcolsep}{4pt}
    \renewcommand{\arraystretch}{1.15}
    \caption{Illustrative quality checks for the four different methods (some examples come from Figure~\ref{fig:retail-interaction}).}
    \vspace{0.1cm}
    \label{tab:quality-control-examples}
    \begin{tabularx}{\linewidth}{@{}>{\raggedright\arraybackslash}p{0.16\linewidth} >{\raggedright\arraybackslash}X >{\raggedright\arraybackslash}p{0.24\linewidth} >{\raggedright\arraybackslash}p{0.18\linewidth}@{}}
        \toprule
        Check & Example failure & Verification evidence & Quality decision \\
        \midrule
        General rule
        & The arguments violate the tool schema.
        & Tool schema check.
        & Traj. filtering \& Step masking \\
        \addlinespace[3pt]
        General model
        & The assistant uses the wrong tool.
        & Task goal, success specification, and execution evidence.
        & Traj. filtering \\
        \addlinespace[3pt]
        Static invariant
        & The assistant submits the exchange before obtaining explicit user confirmation.
        & Domain policy; dialogue preceding the action.
        & Step masking \\
        \addlinespace[3pt]
        Dynamic invariant
        & The assistant reports an extra charge of \$10, although the tool returned \$15.
        & Observed transaction amount and interaction history.
        & Step masking \\
        \bottomrule
    \end{tabularx}
\end{table}

\paragraph{General Rule-based Verification.}
The first layer employs a collection of domain-agnostic rules to identify common quality issues through lightweight, deterministic checks.
These rules are designed to capture errors that can be identified directly from the interaction history, tool definitions, and execution records.
We organize the checks into three categories:

\begin{itemize}[left=0pt]
    \item \textbf{Structural Validity} examines the integrity of the interaction trajectory, including message role ordering, correspondence between tool invocations and responses, and the presence of empty or truncated responses.

    \item \textbf{Tool Invocation Validity} checks whether tool arguments conform to their corresponding schemas, including required parameters, data types, and permissible values.
    It also identifies potential hallucinations by examining whether argument values, particularly entity identifiers, are grounded in preceding user messages or environment observations.

    \item \textbf{Behavioral Consistency} detects anomalous interaction patterns, such as redundant tool invocations, consecutive execution failures, and unsupported claims of tool execution.
\end{itemize}

Each detected issue is associated with an impact level and its corresponding location in the trajectory.
Fundamental structural defects, such as invalid role sequences, lead to trajectory-level rejection, whereas localized issues, such as invalid tool arguments, are recorded as step-level quality annotations.

\paragraph{General Model-based Verification.}
The second layer employs an LLM-based evaluator to assess semantic properties that are difficult to capture through predefined rules.
Its primary objective is to evaluate task completion by examining the interaction history in conjunction with the original task definition and available execution evidence.
The evaluator considers whether the agent has addressed the user's objectives, fulfilled relevant requirements, and resolved the requested subtasks.

This layer provides a trajectory-level assessment of overall task fulfillment and supports additional evaluation criteria according to the requirements of downstream training.
In particular, the assessment is conducted independently of the user simulator's termination decision, since the conclusion of an interaction does not necessarily imply successful task execution.
The resulting judgments can be used to filter trajectories according to the selected completion requirements.

\paragraph{Invariant-based Verification.}
While the preceding layers capture common structural and semantic issues, many execution errors arise from subtle violations of domain-specific policies, temporal dependencies, and contextual constraints.
To enable fine-grained verification of such errors, we adapt the constraint synthesis and validation mechanisms of AgentRx~\cite{barke-etal-2026-agentrx} to the quality control of synthesized agent trajectories.
An invariant specifies a condition that must hold whenever its associated execution context or triggering event occurs.

We first normalize heterogeneous interaction trajectories into a unified intermediate representation that explicitly organizes agent actions, tool invocations, and environment observations into execution steps.
Based on this representation, we construct two complementary types of invariants.

\begin{itemize}[left=0pt]
    \item \textbf{Static Invariants} are derived from domain-specific policy documents and tool schemas independently of individual trajectories.
    They encode reusable constraints governing action preconditions, temporal dependencies, operational restrictions, and capability boundaries.
    For example, a retail agent may be required to authenticate the user before accessing order information and obtain explicit confirmation before performing an irreversible operation.

    \item \textbf{Dynamic Invariants} are synthesized by an LLM for individual trajectories based on their execution contexts and preceding observations.
    They capture context-dependent constraints that cannot be fully specified in advance, particularly numerical correctness, cross-tool data consistency, and dependencies between intermediate execution results.
    For example, when an agent reports a price difference following an order modification, the reported amount should agree with the transaction records returned by the environment.
\end{itemize}

For each execution step, we identify the applicable invariants and evaluate them using either programmatic verification or LLM-based semantic assessment.
Programmatic verification is prioritized for precisely defined constraints, such as numerical relationships and temporal dependencies, while model-based verification accommodates requirements involving more complex semantic interpretations.
Each detected violation is associated with its corresponding execution step, violated constraint, and supporting evidence, enabling fine-grained error localization and attribution.

Finally, we aggregate the verification results across all three layers to produce trajectory-level quality decisions and step-level quality labels.
For retained trajectories, an assistant step flagged by rule-based or invariant-based verification is excluded from the supervised training loss while remaining in the interaction context.
This selective masking mechanism preserves the contextual dependencies of long-horizon trajectories while avoiding direct supervision on erroneous actions.
The resulting quality annotations can also serve as a basis for constructing step-level reward signals for reinforcement learning.

\section{Experiments}
\label{sec:exp}

\subsection{Experimental Setup}
\label{sec:exp-setup}

\subsubsection{Environments}
\label{sec:exp-setup-env}
We use executable environments from four open-source projects, EnvScaler~\citep{songEnvScalerScalingToolInteractive2026}, EnvFactory~\citep{xuEnvFactoryScalingToolUse2026}, $\tau^2$-Bench~\citep{barresTau2BenchEvaluating2025}, and $\tau$-Banking~\citep{shi2026tauknowledge}.
For $\tau^2$-Bench, we use only the Airline and Retail domains. Table~\ref{tab:env-statistics} summarizes the environments.
All four projects provide Python implementations of tools and databases that we can deploy locally. We adapted the environments to preserve their original behavior and manually fixed several bugs that we identified during task validation.

\begin{table}[htbp]
    \centering
    \small
    \caption{Statistics of the environment resources used by \name.}
    \vspace{0.1cm}
    \label{tab:env-statistics}
    \begin{tabularx}{\linewidth}{@{}lrrcX@{}}
        \toprule
        Source & \makecell{Env.\\Num} & \makecell{Total\\tools} & \makecell{Tools per Env.\\Mean (min--max)} & State resources \\
        \midrule
        
        EnvScaler & 191 & 3,548 & 18.58 (10--31) & Executable state definitions and 7,234 official initial scenarios. \\
        EnvFactory & 33 & 278 & 8.42 (1--30) & Code-defined initial states and curated seed data for the eligible environments. \\
        $\tau^2$-Bench & 2 & 30 & 15.00 (14--16) & Airline and Retail databases: 1,000 users and 3,000 reservations/orders. \\
        $\tau$-Banking & 1 & 15 & 15.00 (15--15) & Banking database with 17 tables and a knowledge base of 698 documents. \\
        \bottomrule
    \end{tabularx}
\end{table}

\subsubsection{Models}
\label{sec:exp-setup-model}

Given our computational budget, we conduct the main experiments using Qwen3-4B and Qwen3-8B~\citep{yang2025qwen3} as the target models for post-training and evaluation.

For data synthesis, we employ three strong LLMs, namely GLM-5~\citep{glm2026glm5}, DeepSeek-V4-Flash~\citep{deepseek2026v4}, and DeepSeek-V4.1-Flash~\citep{deepseek2026v41flash}.
These models are used interchangeably across all components requiring LLM inference, including scenario generation, task generation, user simulation, agent execution, and data quality control.
By incorporating multiple LLMs into the synthesis pipeline, we aim to increase the diversity of interaction patterns and reduce potential biases associated with any individual model.

\subsubsection{Training}
\label{sec:exp-setup-train}

We evaluate supervised fine-tuning with and without thinking.
In thinking mode, we split each trajectory into training instances that each end with a single trainable assistant turn. We remove the reasoning traces from all earlier turns to match the conversation format used by Qwen3.
We focus on thinking mode in the main comparisons because it performed better in our initial experiments.

Table~\ref{tab:exp-settings} lists the training hyperparameters. We train all models on Ascend 910B NPUs.

\begin{table}[htbp]
    \centering
    \small
    \caption{Training (supervised fine-tuning) and generation settings.}
    \vspace{0.1cm}
    \label{tab:exp-settings}
    \setlength{\tabcolsep}{10pt}
    \begin{tabular}{@{}lcc@{}}
        \toprule
        Setting & Qwen3-4B & Qwen3-8B \\
        \midrule
        Learning rate & 1.5e-6 & 2e-6 \\
        Global batch size & 128 & 128 \\
        Epochs & 5 & 5 \\
        Maximum sequence length & 16K & 16K \\
        Number of NPUs & 4 & 8 \\
        Thinking & With and without thinking & With thinking \\
        \midrule
        Generation temperature & 0.0 & 0.0 \\
        Maximum decoding length & 40K & 40K \\
        \bottomrule
    \end{tabular}
\end{table}

\subsubsection{Benchmarks and Comparisons}
\label{sec:exp-setup-bench}

\paragraph{Benchmarks.}
We evaluate multi-turn and multi-step interactions on four benchmarks.
For BFCL~\citep{patil2025bfcl}, we report Multi-Turn accuracy.
For $\tau^2$-Bench~\citep{barresTau2BenchEvaluating2025}, we report task success rates separately for Retail and Airline. Given our computational budget, we run each task two or three times and average the results (average@2 or average@3).
For ACEBench~\citep{chenACEBenchWhoWins2025}, we report Multi-Turn and Multi-Step accuracy in the Agent category.
For AppWorld~\citep{trivedi-etal-2024-appworld}, we report the Task Goal Completion (TGC) rate on the test-normal (Test-N) and test-challenge (Test-C) sets. Since our synthesis pipeline does not explicitly generate tool prediction tasks, we use DeepSeek-V4.1-Flash as a fixed API predictor across all AppWorld evaluations.
We use DeepSeek-V4-Flash for all evaluations that require a user simulator.

Table~\ref{tab:benchmark-statistics} summarizes the sizes and environment coverage of the evaluated subsets.
\begin{table}[htbp]
    \centering
    \small
    \caption{Statistics of the benchmark subsets evaluated in this work.}
    \vspace{0.1cm}
    \label{tab:benchmark-statistics}
    \begin{tabularx}{\linewidth}{@{}l>{\raggedright\arraybackslash}Xr>{\raggedright\arraybackslash}X>{\raggedright\arraybackslash}X@{}}
        \toprule
        Benchmark & Evaluated subsets & \makecell{Task\\count} & Environment coverage & Reported metric \\
        \midrule
        BFCL & Multi-Turn (4 sub-categories)  & 800 (200 each) & 8 API classes & Multi-Turn accuracy \\
        $\tau^2$-Bench & Retail \& Airline & 164 (114 \& 50) & 2 customer-service domains & Task success rate, average@2 or average@3 \\
        ACEBench & Multi-Turn \& Multi-Step & 50 (30 \& 20) & 5 API classes & Agent task accuracy \\
        AppWorld & Test-N \& Test-C & 585 (168 \& 417) & 9 apps with 457 APIs & Task Goal Completion (TGC) \\
        \bottomrule
    \end{tabularx}
\end{table}

\paragraph{Comparisons.}
We first compare the original model with its counterpart fine-tuned on our synthesized data.
We further include two baselines obtained by fine-tuning the same model on the publicly released SFT datasets from EnvScaler\footnote{\url{https://huggingface.co/datasets/XXHStudyHard/EnvScaler-SFT-Traj-9K}}~\citep{songEnvScalerScalingToolInteractive2026} and EnvFactory\footnote{\url{https://huggingface.co/datasets/LARK-Lab/EnvFactory-SFT-DeepSeekV4Flash-OpenAI}}~\citep{xuEnvFactoryScalingToolUse2026}, respectively.
To ensure a fair comparison, we match the number of training turns across all datasets through random sampling and adopt identical training hyperparameters for all fine-tuning runs.

\subsubsection{Data Statistics and Analysis}
\label{sec:exp-setup-data}

Table~\ref{tab:exp-data-stats} summarizes the corpus retained after quality filtering, before length filtering and balanced sampling. We count a \emph{user turn} as one user message and a \emph{tool call} as one individual function invocation. A \emph{tool-calling step} is an assistant message containing at least one tool call. Thus, parallel calls in one assistant message count as multiple calls but one step. Steps per user turn are counted from a user message up to the next user message or the end of the trajectory, including intervals with zero calls. These definitions distinguish conversational length from the amount of tool-mediated work within each user turn.

\begin{table}[htbp]
    \centering
    \small
    \setlength{\tabcolsep}{5pt}
    \caption{Statistics of synthesized data after quality filtering. Counts refer to unique retained trajectories and unmasked assistant turns.}
    \vspace{0.1cm}
    \label{tab:exp-data-stats}
    \begin{tabular}{@{}lrrrrrrrr@{}}
        \toprule
        Source & \makecell{Trajectories\\retained} & \makecell{Assistant turns\\retained} & \makecell{Trajectory\\retention (\%)} & \makecell{Turn\\retention (\%)} & \makecell{Avg. user\\turns} & \makecell{Avg. calls\\/ trajectory} & \makecell{Avg. steps\\/ user turn} & \makecell{Avg. tokens\\/ trajectory} \\
        \midrule
     
        EnvScaler & 1,940 & 22,994 & 86.76 & 82.89 & 5.28 & 16.88 & 1.48 & 13,155 \\
        EnvFactory & 1,929 & 22,245 & 92.61 & 90.36 & 5.34 & 14.09 & 1.37 & 7,995 \\
        $\tau^2$-Bench & 4,626 & 44,361 & 99.42 & 91.61 & 4.79 & 6.88 & 1.19 & 8,858 \\
        $\tau$-Banking & 268 & 4,956 & 41.42 & 37.54 & 6.10 & 27.21 & 2.22 & 88,274 \\
        \midrule
        All & 8,763 & 94,556 & 91.10 & 82.96 & 5.06 & 11.30 & 1.34 & 12,048 \\
        \bottomrule
    \end{tabular}
\end{table}

Quality filtering retains 8,763 of 9,619 exported trajectories (91.10\%) and 94,556 of 113,983 assistant turns (82.96\%). Turn retention is lower because we also mask individual steps in retained trajectories. $\tau^2$-Bench accounts for 52.79\% of trajectories, followed by EnvScaler (22.14\%), EnvFactory (22.01\%), and $\tau$-Banking (3.06\%). We rebalance these sources for the main experiments (Section~\ref{sec:exp-env-dynamics}).

EnvScaler and EnvFactory average 16.88 and 14.09 calls per trajectory, respectively, compared with 6.88 for $\tau^2$-Bench. $\tau$-Banking has the most calls per trajectory (27.21) and steps per user turn (2.22), but the lowest trajectory retention rate (41.42\%).
Before splitting, full serialized trajectories average 88,274 tokens for $\tau$-Banking and 12,048 overall.
Few $\tau$-Banking examples fit our 16K training limit (Table~\ref{tab:exp-settings}), so we leave evaluation on this benchmark to future work.

\begin{figure}[!htbp]
    \centering
    \begin{subfigure}[t]{0.32\linewidth}
        \centering
        \includegraphics[width=\linewidth]{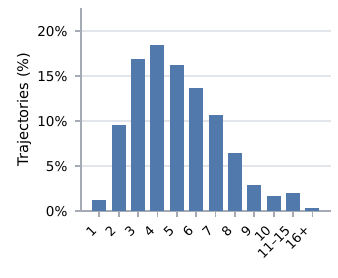}
        \caption{User turns per trajectory.}
        \label{fig:data-user-turns}
    \end{subfigure}\hfill
    \begin{subfigure}[t]{0.32\linewidth}
        \centering
        \includegraphics[width=\linewidth]{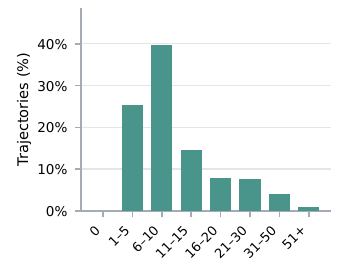}
        \caption{Tool calls per trajectory.}
        \label{fig:data-tool-calls}
    \end{subfigure}\hfill
    \begin{subfigure}[t]{0.32\linewidth}
        \centering
        \includegraphics[width=\linewidth]{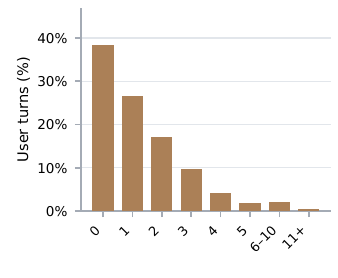}
        \caption{Steps per user turn.}
        \label{fig:data-steps}
    \end{subfigure}
    \caption{Interaction distributions of the retained corpus. Panels (a) and (b) are normalized over 8,763 trajectories; panel (c) is normalized over 44,348 user turns, including zero-step intervals. Parallel tool calls count individually in (b), but contribute one step per assistant message in (c).}
    \label{fig:data-distributions}
\end{figure}

Most trajectories contain several user turns (Figure~\ref{fig:data-user-turns}). In total, 98.78\% contain at least two turns and 75.96\% contain three to seven. The mean is 5.06 turns, and the most common count is four (18.48\%).

Tool use varies more widely (Figure~\ref{fig:data-tool-calls}). The largest group (39.75\%) contains six to ten calls, while 12.40\% of trajectories contain more than twenty. The mean is 11.30 calls per trajectory.

Figure~\ref{fig:data-steps} shows that 35.01\% of user turns lead to at least two tool-calling steps, 26.58\% to exactly one, and 38.41\% to none. The mean of 1.34 steps per user turn includes all zero-step intervals, even when a user message ends the trajectory.

\subsection{Results}
\label{sec:exp-result}

\subsubsection{Preliminary Results on \texorpdfstring{$\tau^2$-Bench}{τ²-Bench}}

We first evaluate our synthesis pipeline on the Retail and Airline domains of $\tau^2$-Bench.
Using OpenClaw as the agent backbone, we synthesize approximately 4,000 trajectories across the two environments.
To match the evaluation format and reduce training costs, we convert the trajectories to a standard function-calling format and remove intermediate reasoning.
We fine-tune Qwen3-4B in non-thinking mode to assess the quality control methods in Section~\ref{sec:arch-qc}.

\begin{wraptable}{r}{0.40\textwidth}
    \centering
    \small
    \setlength{\tabcolsep}{4pt}
    \vspace{-0.5cm}
    \caption{Preliminary results (\%) on $\tau^2$-Bench with Qwen3-4B under different quality control settings.}
    \vspace{-0.1cm}
    \label{tab:preliminary-tau2}
    \begin{tabular}{@{}lrrr@{}}
        \toprule
        Quality Control & Airline & Retail & Avg. \\
        \midrule
        Original Model & 15.00 & 25.00 & 20.00 \\
        \midrule
        Direct SFT & 33.33 & 40.07 & 36.70 \\
        $\;\;$+ Rule & 36.67 & 40.37 & 38.52 \\
        $\;\;\;\;$+ Model & 26.67 & 39.47 & 33.07 \\
        $\;\;\;\;$+ Static & \textbf{43.33} & 40.93 & \textbf{42.13} \\
        $\;\;\;\;$+ Static + Dynamic & 42.00 & \textbf{41.73} & 41.87 \\
        \bottomrule
    \end{tabular}
    \vspace{-0.5cm}
\end{wraptable}

Table~\ref{tab:preliminary-tau2} shows how each quality control setting affects performance.

\textbf{Effectiveness of Synthesized Data.}
Even without quality control, fine-tuning on our synthesized trajectories improves the average success rate from 20.00\% to 36.70\%.
This demonstrates the effectiveness of collecting training trajectories through real agent frameworks and executable environments, even when converted into a simplified function-calling format.

\textbf{Complementarity of Rule-based and Invariant-based Verification.}
General rule-based verification improves the average performance by 1.82 percentage points, while incorporating static invariants yields a further improvement of 3.61 percentage points.
These results highlight the value of domain-specific constraints in complementing general quality checks.
However, the additional benefits of dynamic invariants remain inconclusive.

\textbf{Limitations of Trajectory-level Filtering.}
Interestingly, incorporating model-based verification decreases the average performance by 5.45 percentage points compared with rule-based verification alone.
A possible explanation is that filtering trajectories based on task completion introduces a selection bias toward simpler tasks, discarding complex trajectories that are partially completed but still contain valuable supervision signals.
This observation motivates fine-grained step-level quality control to better preserve useful supervision from challenging tasks.

\subsubsection{Main Comparisons}
% Requires \usepackage{booktabs,multirow} and \usepackage[table]{xcolor}.
% Overall averages the four displayed benchmark averages, then rounds half up to two decimals.
\begin{table}[thbp]
    \centering
    \small
    \setlength{\tabcolsep}{7.5pt}
    \renewcommand{\arraystretch}{1.10}
    \setlength{\belowcaptionskip}{5pt}
    \caption{Main results (\%) with matched training turn counts and hyperparameters across fine-tuning runs. MT and MS denote Multi-Turn and Multi-Step. Overall is the unweighted mean of the four benchmark scores. For each model, \textbf{bold} and \underline{underlining} mark the best and second-best scores, respectively.}
    \vspace{0.1cm}
    \label{tab:main-results}
    \begin{tabular}{@{}l*{11}{c}@{}}
        \toprule
        \multirow{2}{*}{Setting} & BFCL & \multicolumn{3}{c}{$\tau^2$-Bench} & \multicolumn{3}{c}{ACEBench Agent} & \multicolumn{3}{c}{AppWorld} & \multirow{2}{*}{Overall} \\
        \cmidrule(lr){2-2}\cmidrule(lr){3-5}\cmidrule(lr){6-8}\cmidrule(lr){9-11}
        & \textit{MT Avg.} & \textit{Retail} & \textit{Airline} & \textit{Avg.} & \makebox[2.6em]{\textit{MT}} & \makebox[2.6em]{\textit{MS}} & \textit{Avg.} & \textit{Test-N} & \textit{Test-C} & \textit{Avg.} & \\
        \midrule
        \rowcolor{gray!15}
        \multicolumn{12}{@{}l}{\textbf{Qwen3-4B}} \\
        Original & 30.25 & 34.50 & 26.67 & 30.58 & 26.7 & 45.0 & 35.9 & 16.7 & \underline{7.9} & 12.3 & 27.26 \\
        + EnvScaler & \textbf{39.13} & 40.35 & \underline{32.00} & 36.18 & 30.0 & \underline{50.0} & \underline{40.0} & 16.1 & 7.2 & 11.7 & \underline{31.75} \\
        + EnvFactory & \underline{36.62} & \underline{46.05} & 27.00 & \underline{36.52} & \underline{36.7} & 30.0 & 33.4 & \textbf{19.6} & \textbf{10.3} & \textbf{15.0} & 30.39 \\
        + Our Data & 34.88 & \textbf{49.56} & \textbf{37.00} & \textbf{43.28} & \textbf{43.3} & \textbf{55.0} & \textbf{49.2} & \underline{17.3} & 7.4 & \underline{12.4} & \textbf{34.94} \\
        \midrule
        \rowcolor{gray!15}
        \multicolumn{12}{@{}l}{\textbf{Qwen3-8B}} \\
        Original & 36.38 & 43.86 & 30.00 & 36.93 & 33.3 & \textbf{55.0} & 44.2 & \underline{20.8} & \underline{11.5} & \underline{16.2} & 33.43 \\
        + EnvScaler & \underline{41.50} & 44.30 & \underline{31.00} & 37.65 & \underline{36.7} & \textbf{55.0} & \textbf{45.8} & 20.2 & \underline{11.5} & 15.9 & \underline{35.21} \\
        + EnvFactory & 37.62 & \underline{47.37} & 29.00 & \underline{38.19} & \textbf{40.0} & \underline{50.0} & \underline{45.0} & 17.9 & 11.3 & 14.6 & 33.85 \\
        + Our Data & \textbf{43.75} & \textbf{52.19} & \textbf{50.00} & \textbf{51.09} & \textbf{40.0} & 45.0 & 42.5 & \textbf{23.8} & \textbf{16.1} & \textbf{20.0} & \textbf{39.34} \\
        \bottomrule
    \end{tabular}
\end{table}

Table~\ref{tab:main-results} compares the original models with models fine-tuned on each of the three datasets.
Fine-tuning on \name data yields the highest Overall score at both model sizes. Qwen3-4B improves from 27.26\% to 34.94\%, and Qwen3-8B improves from 33.43\% to 39.34\%. These scores exceed those of EnvScaler, the strongest baseline overall, by 3.19 and 4.13 percentage points, respectively.

The largest gain over the original models, averaged across both sizes, comes from $\tau^2$-Bench (13.43 percentage points). Success rates increase by 12.70 points for Qwen3-4B and 14.16 points for Qwen3-8B. These are in-domain gains because our training environments include both Retail and Airline.

The gains also extend beyond these two domains. For example, Qwen3-4B improves from 35.9\% to 49.2\% on ACEBench Agent, and Qwen3-8B improves from 16.2\% to 20.0\% on AppWorld.
The ablation in Section~\ref{sec:exp-env-dynamics} provides further evidence that broader environment coverage can improve generalization across benchmarks.

\subsubsection{Ablation on Environment Coverage and Composition}
\label{sec:exp-env-dynamics}
To examine how environment coverage and data composition affect performance, we compare six settings:
\begin{itemize}[left=0pt]
    \item \textit{Only $\tau^2$-Bench} uses the Airline and Retail domains (2 environments).
    \item \textit{$\tau^2$-Bench + EnvFactory} adds 33 EnvFactory environments to these two domains (35 total).
    \item \textit{$\tau^2$-Bench + EnvScaler} combines the two domains with 191 EnvScaler environments (193 total).
    \item \textit{EnvFactory + EnvScaler} combines the two collections (224 environments).
    \item \textit{All} includes all four sources, including $\tau$-Banking (227 environments).
    \item \textit{All balanced} uses the same 227 environments with the sampling distribution used in our main experiments.
\end{itemize}

\begin{figure}[thbp]
    \centering
    \includegraphics[width=\linewidth]{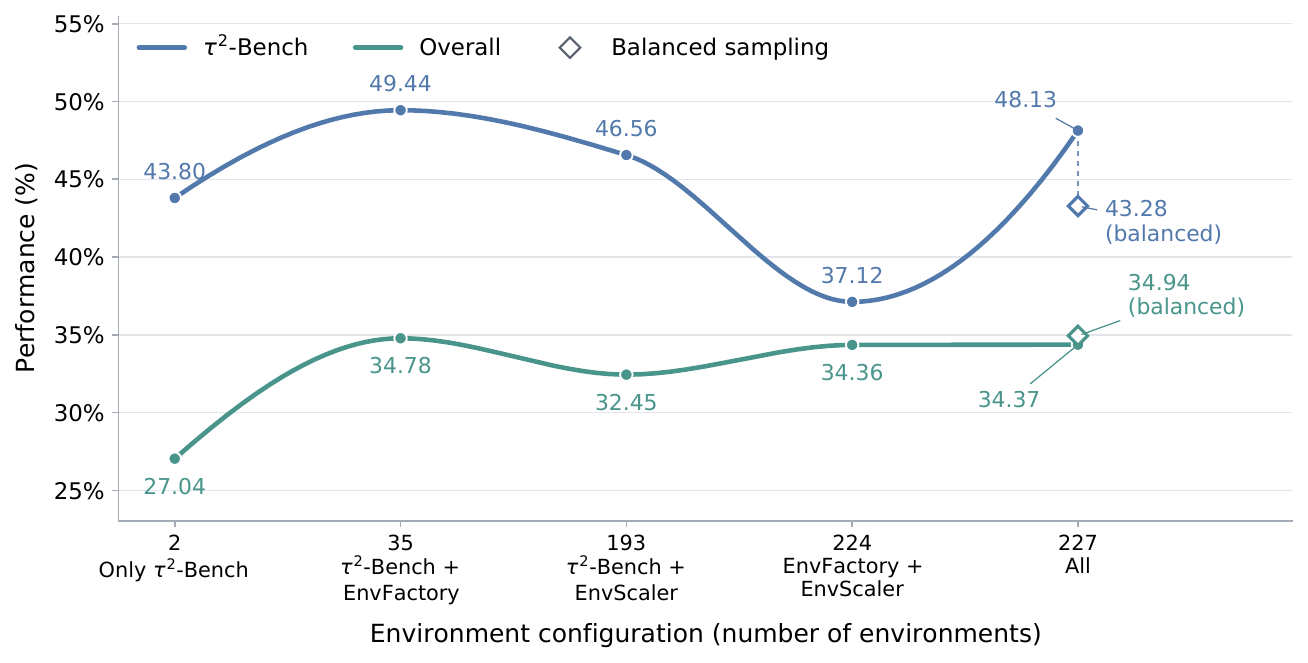}
    \caption{Effect of environment coverage and sampling on Qwen3-4B. The curves show $\tau^2$-Bench success rates and Overall scores across the four benchmarks. Hollow diamonds mark \textit{All balanced}.}
    \label{fig:environment-ablation}
\end{figure}

Figure~\ref{fig:environment-ablation} compares Qwen3-4B across these six settings. We order the configurations by environment count. \textit{All} and \textit{All balanced} share the same horizontal position because they differ only in sampling.

Training Qwen3-4B only on $\tau^2$-Bench yields 43.80\% on that benchmark and 27.04\% overall. Adding EnvFactory raises the Overall score to 34.78\%, while adding the larger EnvScaler collection yields 32.45\%. This difference suggests that the choice of environments matters alongside their number.
The EnvFactory--EnvScaler mixture achieves 34.36\% overall, but its $\tau^2$-Bench score falls to 37.12\% without in-domain data.
Using all four sources yields 34.37\% overall and 48.13\% on $\tau^2$-Bench. Balancing the mixture, primarily by downsampling $\tau^2$-Bench trajectories, raises the Overall score to 34.94\%, the highest among the six settings, while reducing the $\tau^2$-Bench score to 43.28\%.
Compared with training on $\tau^2$-Bench alone, the balanced mixture gains 7.90 percentage points overall at a cost of 0.52 points on the in-domain benchmark.

\subsubsection{Training Dynamics}
\label{sec:exp-train-dynamics}
\begin{figure}[htbp]
    \centering
    \includegraphics[width=0.76\linewidth]{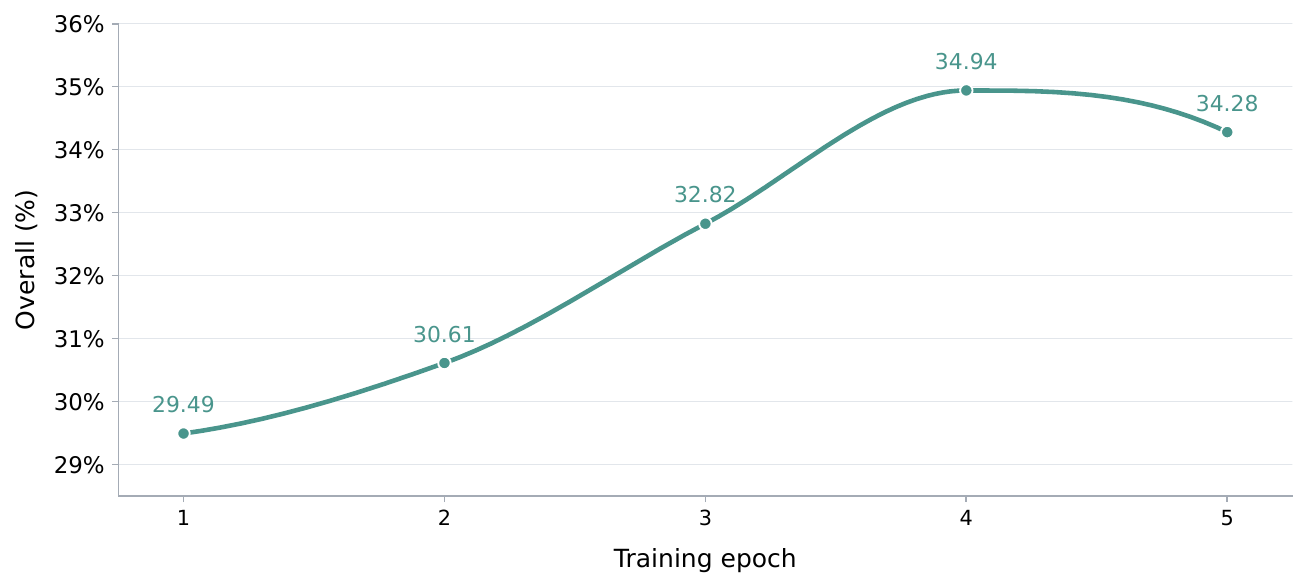}
    \caption{Training dynamics of Qwen3-4B over five epochs. The mean score across the four benchmarks peaks at 34.94\% at epoch 4.}
    \label{fig:training-dynamics}
\end{figure}

Figure~\ref{fig:training-dynamics} tracks the Overall score of Qwen3-4B over five epochs. The score rises from 29.49\% at epoch 1 to 34.94\% at epoch 4, a gain of 5.45 percentage points, before declining to 34.28\% at epoch 5. We select the epoch 4 checkpoint and stop training after five epochs.

\section{Conclusion and Future Work}
\label{sec:conclusion}

This report introduces \name{}, a modular framework for synthesizing agent training trajectories grounded in executable environments.
The framework separates capabilities, user intentions, and environmental rules, jointly generates tasks and their corresponding success specifications, and collects interaction trajectories through adaptive user simulation and interchangeable agent backbones.
Its quality control mechanism combines general rule-based checks, model-based assessment, and invariant-based verification, supporting both trajectory-level filtering and selective masking of erroneous assistant steps.
Experiments demonstrate that models trained on trajectories synthesized by our framework achieve competitive performance compared with those trained on existing datasets.

To further improve both the scale and quality of synthesized data, we identify several promising future directions.

\paragraph{Natural Long-Horizon Tasks.}
Extending task horizons should preserve the coherence of the underlying user objective.
Realistic long-horizon tasks emerge from latent dependencies among subtasks rather than their straightforward concatenation.
For example, organizing a trip may involve coordinating approvals and reservations, accommodating changes in availability, and recovering from disruptions, all while adhering to the same budget and schedule.
The interplay among these requirements naturally gives rise to long-horizon tasks.
Future task generation could implicitly capture such dependencies by leveraging the underlying relationships among different elements of the environment.
This, in turn, requires more coherent environment design.

\paragraph{Estimating and Controlling Difficulty.}
As models become more capable, they require increasingly complex training instances.
However, difficulty is inherently relative, depending on both the task itself and the capabilities of the target model.
Reliably estimating and controlling task difficulty during data synthesis therefore remains an open challenge, particularly given the rapid advancement of LLM capabilities.
A common approach to estimating task difficulty involves conducting multiple independent attempts to solve the same task and measuring the resulting success rate.
However, the validity of this estimate depends on the reliability of the success criteria established during task generation, further underscoring the importance of reliable task generation.
Controlling task difficulty \emph{a priori} remains equally challenging, as current approaches largely rely on the ability of LLMs to follow prompt-based instructions, with limited guarantees of achieving the intended difficulty.
The broader research community would benefit from more systematic guidelines for both difficulty estimation and control.

\paragraph{General-Purpose Simulation of Real Environments.}
The current framework relies on executable environments developed in prior work. This limits its coverage and makes expansion to new domains a substantial engineering effort.
A broader research direction involves developing world models capable of simulating tool-mediated observations and state transitions across a wider range of real-world workflows.
However, our recent exploration~\citep{zeng2026artis} suggests that current LLMs remain far from serving as reliable world models.
On the one hand, more reliable simulation requires richer knowledge of the underlying environment or more detailed specifications, including source code, initial states, and state transition rules.
On the other hand, increasingly detailed specifications demand greater validation efforts to ensure their accuracy and consistency, introducing challenges similar to those encountered when constructing executable environments.
Finding a better balance between simulation fidelity and the cost of environment specification and validation remains an open research direction.

% \clearpage
\printbibliography[title={References}]

% % \clearpage
% \appendix
% \input{appendix}

\end{document}